\pdfoutput=1

\documentclass[10pt,twocolumn,letterpaper]{article}

\usepackage[pagenumbers]{cvpr} 

\usepackage[T1]{fontenc}

\usepackage{cuted}
\usepackage{placeins}  

\usepackage{colortbl}
\definecolor{firstc}{HTML}{F4A6A8}
\definecolor{secondc}{HTML}{FCD8AE}
\newcommand{\first}[1]{\cellcolor{firstc}#1}
\newcommand{\second}[1]{\cellcolor{secondc}#1}
\newcommand{\hl}[2]{{\setlength{\fboxsep}{1pt}\colorbox{#1}{#2}}}

\newcommand{\TODO}[1]{\textbf{\color{red}[TODO: #1]}}

 \definecolor{cvprblue}{rgb}{0.21,0.49,0.74}
\usepackage[pagebackref,breaklinks,colorlinks,allcolors=cvprblue]{hyperref}

\usepackage{algorithm}
\usepackage{algpseudocode}
\AtEndPreamble{\crefname{algorithm}{Alg.}{Algs.}\Crefname{algorithm}{Algorithm}{Algorithms}}
\def\confName{CVPR}
\def\confYear{2027}

\title{RePhase Forcing: Training-Free Long Video Generation via \\ Temporal RoPE Rephasing}

\author{Taiquan Chen$^{*}$ \qquad Chunshi Wang$^{*}$ \qquad Yawei Luo$^{\dagger}$\\
Zhejiang University\\
{\tt\small roy.chentq@zju.edu.cn \quad chunshiwang@zju.edu.cn \quad yaweiluo@zju.edu.cn}\\
{\small $^{*}$Equal contribution \quad $^{\dagger}$Corresponding author}
}
 
\begin{document}
\maketitle
\begin{strip}
    \centering
    \includegraphics[width=\linewidth]{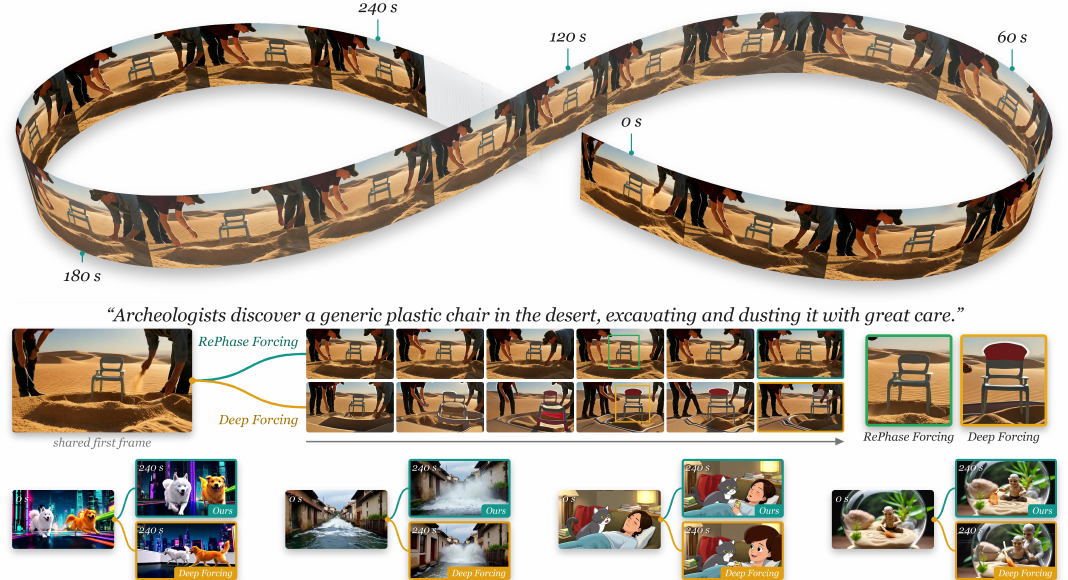}
    \captionsetup{hypcap=false}
    \captionof{figure}{
        \textbf{Multi-minute video generation with RePhase Forcing.}
        Top: a 240\,s video generated by RePhase Forcing on Self Forcing.
        Middle: from the same first frame, the chair stays intact under RePhase Forcing (upper row) but turns red under Deep Forcing~\citep{yi2025deepforcing} (lower row); boxed regions are enlarged on the right.
        Bottom: four more prompts at 240\,s, RePhase Forcing (teal) vs.\ Deep Forcing (yellow).
    }
    \label{fig:teaser}
    \captionsetup{hypcap=true}
\end{strip}
 \begin{abstract}
Autoregressive video diffusion enables continuous generation with a fixed-size key--value (KV) cache, yet long rollouts still suffer from identity drift and quality degradation.
Recent sink-based approaches retain opening frames as persistent anchors and remap their temporal positions within a sliding window.
However, retaining these frames does not ensure that they are used.
At the far end of the window they are attended far less than the frames near the current chunk, and moving them closer affects each temporal Rotary Position Embedding (RoPE) band differently.
We introduce \textbf{RePhase Forcing}, a training-free framework for selective temporal rephasing.
For a given cache layout, it automatically selects bands for rephasing from frame-wise attention responses, within a range set by the temporal scale of the cache.
During denoising, it shifts the encoded sink positions closer to current queries only within these selected bands, strengthening long-range anchoring while preserving relative inter-frame spacing.
Requiring no parameter updates or additional KV-cache budget, RePhase Forcing improves subject consistency across minute-long and multi-minute generation while maintaining competitive motion dynamics, and achieves the highest VBench-Long Total score among training-free methods on Self Forcing.
Applied without modification to Causal Forcing and LongLive, it brings consistent gains on both.
Project page: \url{https://ubinaroy.tech/RePhase-Forcing/}
\end{abstract} \section{Introduction}
\label{sec:intro}

Video diffusion models have achieved remarkable quality in generating short clips~\citep{wan2025,kong2024hunyuanvideo,yang2024cogvideox}.
Applications such as film and virtual production, live streaming, and interactive content creation call for long videos that remain coherent over minutes~\citep{yang2025longlive,yi2025deepforcing}.
Autoregressive video diffusion models~\citep{yin2025causvid,huang2025selfforcing,zhu2026causalforcing} are well suited to this setting, as they generate videos chunk by chunk while conditioning on previously generated frames through a key--value (KV) cache.
However, the bounded cache discards earlier context as generation proceeds, leading to identity drift and steady quality degradation over long horizons.

\begin{figure}[t]
    \centering
    \includegraphics[width=0.92\linewidth]{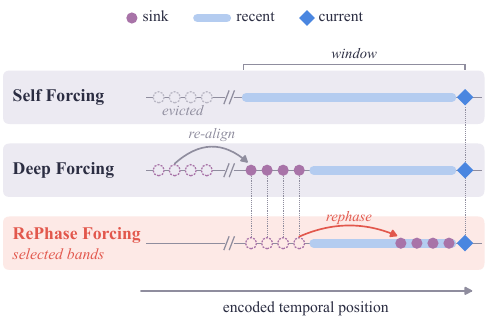}
    \caption{\textbf{Where the opening frames sit for the current chunk.}
    Self Forcing evicts the opening frames once the window rolls.
    Deep Forcing keeps them as a sink and realigns their temporal positions, but they remain at the far end of the window.
    RePhase Forcing leaves the cache unchanged and, in selected temporal RoPE bands only, moves the sink next to the current chunk.}
    \label{fig:cache_compare}
\end{figure}

To retain early context, recent methods preserve the opening frames in the cache as an attention sink~\citep{xiao2024streamingllm,liu2025rollingforcing,yang2025longlive,yi2025deepforcing,li2026rollingsink}, and realign their temporal positions to stay within the pretrained positional range~\citep{yi2025deepforcing,yesiltepe2026infinityrope,kim2026memrope}.
These designs keep the opening content available throughout generation, yet keeping it in the cache does not guarantee that it is effectively used.
Realignment~\citep{yi2025deepforcing} places the sink at the far end of the context window (\cref{fig:cache_compare}), where it is attended far less than the frames near the current chunk, and the subject can still drift from its initial appearance over long rollouts (\cref{fig:teaser}).
This suggests that long-horizon consistency depends not only on what is retained in the cache, but also on how it is read.
A direct remedy is to add a positive bias to the sink logits~\citep{xu2026recapforcing}, but its gain saturates and the motion decreases as the bias grows larger.

A natural approach is to move the encoded sink positions closer to the current frames.
Under standard Rotary Position Embedding (RoPE)~\citep{su2024rope}, however, changing a frame's temporal position shifts the phase of every temporal band.
We call the resulting change in the attention to each sink frame the attention response of a band.
It varies markedly across bands and across sink frames (\cref{sec:analysis_response}), and this heterogeneity carries over to generation: the effect of rephasing depends on which bands and which sink frames are adjusted.
These observations motivate selecting bands for each cache layout from frame-wise attention responses, within a range set by the temporal scale of the cache, namely its sink and window sizes.

 \begin{figure*}[t]
    \centering
    \IfFileExists{fig/overview.pdf}{\includegraphics[width=0.94\textwidth]{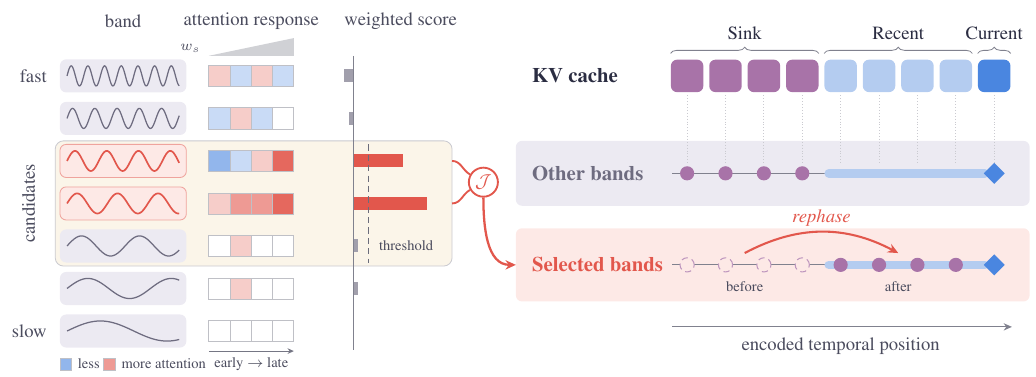}}{\fbox{\parbox[c][0.28\textwidth][c]{0.98\textwidth}{\centering\TODO{fig/overview.pdf}}}}
    \caption{\textbf{Overview of RePhase Forcing.}
    \emph{Left:} offline band selection. Each candidate band at the temporal scale of the cache is rephased alone from the same Deep Sink state, and the change in attention to each sink frame is measured (red for more, blue for less, illustrative values). The responses are weighted toward the later sink frames ($w_s$, \cref{eq:score}), and the bands with a sufficiently large score form the set $\mathcal{J}$ (\cref{eq:select}).
    \emph{Right:} rephasing at read time (\cref{eq:rephase}). In the bands of $\mathcal{J}$, the sink keys are rotated as if the sink were close to the current chunk. All other bands keep their Deep Sink positions, and the cache content is unchanged.}
    \label{fig:overview}
\end{figure*}
 Based on these observations, we propose \textbf{RePhase Forcing}, a training-free framework that selectively rephases the cached sink keys in long video generation.
For a given cache layout, it automatically selects the bands to be rephased from frame-wise attention responses, within a range set by the temporal scale of the cache.
During generation, it applies a shared positional shift to the sink keys only within the selected bands, bringing them closer to the current frames while preserving their relative temporal spacing.
RePhase Forcing leaves the model parameters and the cached content untouched and requires no additional KV-cache budget or architectural change.

Our contributions are summarized as follows:
\begin{itemize}
    \item We show that the attention to retained sink frames responds heterogeneously to positional shifts, both across temporal RoPE bands and across sink frames, which motivates rephasing the sink selectively.
    \item We propose RePhase Forcing, a training-free framework that selects temporal bands for each cache layout from their attention responses and rephases the sink keys only within these bands at read time, without modifying model parameters or increasing the KV-cache budget.
    \item On Self Forcing~\citep{huang2025selfforcing}, for both minute-long and multi-minute generation, RePhase Forcing achieves the highest VBench-Long Total and the best subject and background consistency among training-free methods. It also improves Causal Forcing~\citep{zhu2026causalforcing} and LongLive~\citep{yang2025longlive} without modification, and its selection rule adapts to different cache layouts.
\end{itemize} \section{Related Work}
\label{sec:related_work}

\noindent\textbf{Autoregressive video diffusion.}
Video diffusion models built on diffusion transformers~\citep{peebles2023dit,wan2025,kong2024hunyuanvideo,yang2024cogvideox} produce high-quality short clips.
Because they denoise all frames jointly with bidirectional attention, their computational cost grows rapidly with video length, and frames cannot be streamed during generation.
Training-free methods extend bidirectional models through noise rescheduling, temporal-attention blending, or queue-based denoising~\citep{qiu2024freenoise,lu2024freelong,kim2024fifo}.
Autoregressive video diffusion instead generates frames or chunks conditioned on preceding content~\citep{chen2024diffusionforcing,ruhe2024rolling,jin2024pyramidflow,teng2025magi1,chen2025skyreelsv2,zhang2025framepack,kodaira2025streamdit}, with causal architectures supporting KV caching for efficient context reuse.
CausVid~\citep{yin2025causvid} distills bidirectional teachers into few-step causal generators with distribution matching~\citep{yin2024dmd}, while Self Forcing~\citep{huang2025selfforcing} uses self-generated training rollouts to reduce the training--inference gap.
Later works improve causal distillation and extend it to longer videos through better initialization, training on longer rollouts, and cache designs for streaming~\citep{zhu2026causalforcing,zhao2026causalforcingpp,cui2025selfforcingpp,liu2025rollingforcing,yang2025longlive,chen2025infiniteforcing,lu2025rewardforcing,li2025svi,yuan2026helios,zhuang2026selfgradientforcing,yang2026incontextforcing}.
Our method operates on pretrained Self Forcing, Causal Forcing, and LongLive models, modifying temporal positional encoding at inference without updating model parameters.

\smallskip
\noindent\textbf{KV cache and memory management.}
Following the attention-sink principle~\citep{xiao2024streamingllm}, video methods preserve initial frames as persistent context~\citep{liu2025rollingforcing,yang2025longlive,yi2025deepforcing,li2026rollingsink,li2026freqforcing}.
Deep Forcing~\citep{yi2025deepforcing} uses a deeper sink and compresses the rest of the cache (Participative Compression), keeping the tokens that receive the most attention.
Other methods aggregate history into evolving memory tokens~\citep{kim2026memrope}, maintain addressable visual memory~\citep{wu2026worldtrace}, compress or select the retained history~\citep{zhao2026relaxforcing,mao2026packforcing,meng2026tethercache,shi2026surpriseforcing,ji2025memflow}, or adapt cache policies to temporal dependencies across attention heads~\citep{ji2026forcingkv,tian2026headforcing,chen2026pyramidforcing,shen2026headcast}.
Beyond retention, attention weighting directly controls how cached context contributes to generation.
Recency Forcing~\citep{recencyforcing2026} adds a logit bias that suppresses distant context, with a strength that depends on the temporal distance and the denoising step.
RECAP-Forcing~\citep{xu2026recapforcing} combines an appearance-novelty memory bank with a constant positive bias on sink logits.
These added bias terms are independent of the current query and key content.
RePhase Forcing instead preserves the retained tokens and cache budget while rotating sink keys in selected temporal RoPE bands.
The resulting logit adjustment depends on the query--key interaction within those bands.

\smallskip
\noindent\textbf{Temporal rotary position embedding.}
RoPE~\citep{su2024rope} represents positional relationships through rotations at multiple frequencies.
Positional interpolation~\citep{chen2023pi}, NTK-aware scaling~\citep{bloc97ntk}, and YaRN~\citep{peng2023yarn} extend context by rescaling positions or frequencies.
For video diffusion, RIFLEx~\citep{zhao2025riflex} reduces an intrinsic frequency associated with temporal repetition during length extrapolation, and FreeLOC~\citep{tian2026freeloc} maps relative positions beyond the training range back into it, in the layers that are most sensitive to them.
Analyses of rotary frequencies~\citep{barbero2025round} and temporal frequency allocation~\citep{wei2025videorope} further motivate treating frequency bands differently.
In autoregressive video generation, FLEX~\citep{li2026flex} interpolates the low temporal frequencies and extrapolates the high ones, whereas LoL~\citep{lu2026lol} introduces head-wise RoPE jitter to mitigate sink collapse.
Streaming methods also remap temporal coordinates through moving reference frames~\citep{yesiltepe2026infinityrope}, online position indexing~\citep{kim2026memrope}, bounded memory positions~\citep{wu2026worldtrace}, or realigned sink positions~\citep{yi2025deepforcing}.
Building on bounded sink realignment, RePhase Forcing applies a shared temporal offset only to selected temporal bands of the sink keys.
We select them from the attention response measured for each sink frame, within a range set by the cache layout.
This intervention preserves the pretrained RoPE frequencies and leaves non-sink keys and unselected bands unchanged. \section{Method}
\label{sec:method}

A sink cache keeps the opening frames, but keeping them does not ensure that they are read.
We first examine how a pretrained model reads its sink and how this reading responds to an encoded shift (\cref{sec:analysis_response}).
A shift raises the sink attention in only a few temporal bands, and these bands differ in which sink frames they raise.
This leads to RePhase Forcing (\cref{sec:selection}, \cref{fig:overview}).

\subsection{Preliminaries}
\label{sec:prelim}

\noindent\textbf{Autoregressive generation with a sink cache.}
An autoregressive video diffusion model generates a video chunk by chunk, each chunk attending to previously generated frames through a KV cache.
As in Self Forcing~\citep{huang2025selfforcing}, each chunk is denoised in a few steps that read the cache, and a final pass over the clean chunk writes its keys and values into it.
Following Deep Forcing~\citep{yi2025deepforcing}, the first $S$ latent frames are kept permanently as an opening attention sink, indexed from earliest to latest by $s=0,\dots,S-1$.
The visible window holds $W$ latent frames in total, made up of the sink, the recent frames, and the current chunk.

\smallskip
\noindent\textbf{Temporal RoPE.}
The models we study are built on Wan2.1~\citep{wan2025}, which uses a factorized 3D RoPE~\citep{su2024rope}.
In each attention head, the temporal part consists of $22$ complex channel pairs, which we call temporal bands $j=0,\dots,21$, with frequencies $\omega_j = 10000^{-2j/44}$.
A larger $j$ rotates more slowly.
Let $q_j,k_j\in\mathbb{C}$ denote the band-$j$ components of a query $\mathbf{q}$ and a key $\mathbf{k}$ \emph{before} RoPE, at temporal positions $t_q$ and $t_k$.
RoPE encodes them as $\hat{q}_j=q_j e^{i\omega_j t_q}$ and $\hat{k}_j=k_j e^{i\omega_j t_k}$, and, omitting the common attention scaling, the temporal contribution to the logit is
\begin{equation}
    \ell_{\mathrm{t}}(\mathbf{q},\mathbf{k}) = \sum_{j=0}^{21} \mathrm{Re}\!\left[\hat{q}_j \overline{\hat{k}_j}\right]
    = \sum_{j=0}^{21} \mathrm{Re}\!\left[q_j \overline{k_j}\, e^{i\omega_j (t_q-t_k)}\right].
    \label{eq:rope_logit}
\end{equation}
The logit depends on positions only through the distance $t_q-t_k$.
If the key is encoded $\delta$ positions closer to the query, its band-$j$ term becomes
\begin{equation}
    \mathrm{Re}\!\left[q_j \overline{k_j}\, e^{i\omega_j (t_q-t_k-\delta)}\right]
    = \mathrm{Re}\!\left[\hat{q}_j\, \overline{\tilde{k}_j}\right],
    \label{eq:shift}
\end{equation}
where $\tilde{k}_j=\hat{k}_j\, e^{i\omega_j \delta}$ is the encoded key rotated by the phase $\omega_j\delta$.
The same shift is a large rotation in fast bands and a small one in slow bands, and it can be applied to each band separately, leaving the others unchanged.

\smallskip
\noindent\textbf{Deep Sink.}
Once the window starts to roll, Deep Forcing re-rotates the cached sink keys so that they stay at a bounded distance from the current chunk.
Sink frame $s$ then lies $W-s$ positions before the first frame of the current chunk, farther than every recent frame (\cref{fig:cache_compare}).
We call this cache \emph{Deep Sink} and $(S,W)$ its layout.
In every band, it places the sink at the far end of the window.

\begin{figure}[t]
    \centering
    \includegraphics[width=\linewidth]{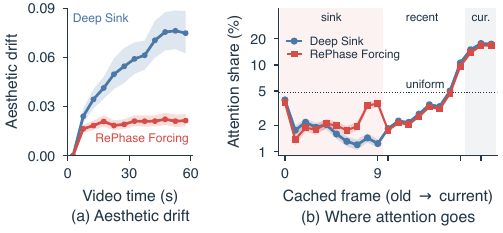}
    \caption{\textbf{How the sink is read} (Self Forcing, Deep Sink layout with $S=10$, $W=21$).
    (a)~Aesthetic drift~\citep{yi2025deepforcing}, the absolute difference in aesthetic quality between each 5\,s window and the first 5\,s (60\,s videos, 128 prompts). Deep Sink keeps drifting, whereas RePhase Forcing stays stable.
    (b)~Attention share of each cached frame for the current chunk. Deep Sink gives the sink frames little attention, and rephasing raises the later ones, while the recent frames keep almost all of their share.}
    \label{fig:response}
\end{figure}
 \begin{figure*}[t]
    \centering
    \includegraphics[width=\linewidth]{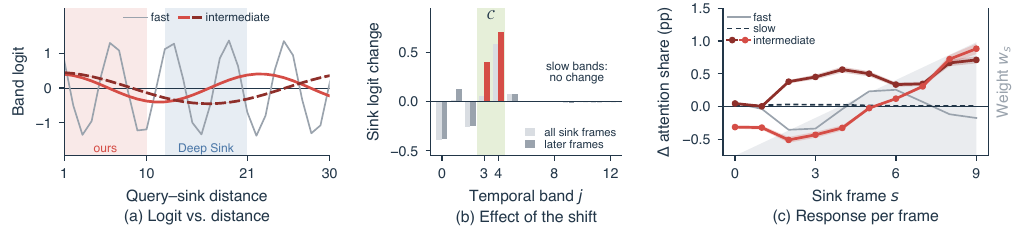}
    \caption{\textbf{How the reading responds to distance} (Self Forcing, Deep Sink layout with $S=10$, $W=21$).
    (a)~The mean logit of a band oscillates with the encoded query--sink distance. Shading marks the sink distances in Deep Sink and after rephasing.
    (b)~Change in the sink logit of each band when the sink is moved from its Deep Sink distances to those after rephasing, averaged over all sink frames or weighted toward the later ones. Fast bands lose or gain little, slow bands do not change, and the bands in $\mathcal{C}$ (\cref{eq:candidates}) gain most.
    (c)~Change $\Delta(j,s)$ in the attention share of sink frame $s$ when band $j$ alone is moved, in percentage points (pp). The gray ramp is $w_s$ of \cref{eq:score}.}
    \label{fig:shift}
\end{figure*}
 
\subsection{Kept does not mean read}
\label{sec:analysis_response}

\noindent\textbf{The sink is read weakly.}
We analyze Deep Sink on Self Forcing.
Although Deep Sink keeps the opening frames throughout generation, its videos still degrade steadily over time (\cref{fig:response}a).
To see why, we measure the share of the current chunk's attention that falls on each cached frame.
The sink frames together receive much less attention than uniform attention over the window would give them, and the later sink frames receive the least, far less than the nearest recent frames (\cref{fig:response}b).
The opening is kept but only weakly read.
\Cref{sec:ablation} tests in generation how the sink should be read.

\smallskip
\noindent\textbf{A shift acts differently on each band.}
A natural remedy is to encode the sink closer to the current chunk.
By \cref{eq:shift}, such a shift rotates each band by a different phase, and $\omega_j$ spans nearly four orders of magnitude, so the same shift turns the fastest band by over a cycle and leaves the slowest almost unchanged.
To see what this does to the logit, we keep the queries of the current chunk and the sink keys unchanged and vary only the distance encoded between them.
The mean logit of each band then oscillates with the distance, with period $2\pi/\omega_j$ and its peak near zero distance (\cref{fig:shift}a).
How a shift acts depends on where the window falls on this oscillation.
A \emph{fast band}, whose half-period is shorter than the sink, already places the sink frames at quite different phases, so a shift moves some of them up and others down.
A \emph{slow band}, whose half-period exceeds the window, hardly changes across it (\cref{fig:shift}b), so a shift barely changes its logit.
In a \emph{band of intermediate scale}, the far and the near sink positions land on clearly different parts of the curve.
To see how this reaches attention, we move the sink next to the current chunk in a single band $j$, starting from a fixed Deep Sink state, and record the change $\Delta(j,s)$ in the attention share of each sink frame $s$ (\cref{fig:shift}c).

\begin{figure*}[t]
    \centering
    \includegraphics[width=\linewidth]{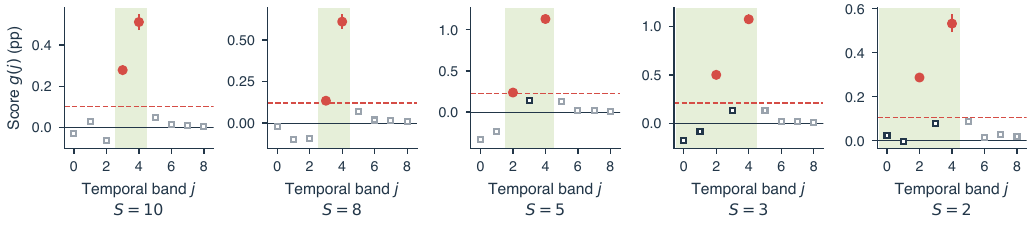}
    \caption{\textbf{Band selection for different sink sizes} (Self Forcing, $W=21$, 16 prompts).
    Position-weighted score $g(j)$ of each temporal band (\cref{eq:score}).
    Shading marks the probed range $\mathcal{C}$ of \cref{eq:candidates}, the dashed line the threshold of \cref{eq:select}, and filled circles the selected set $\mathcal{J}$.
    For $S=10$ and $S=8$ both candidates respond, while for smaller sinks the range holds more bands than the model responds to.}
    \label{fig:selection}
\end{figure*}

\smallskip
\noindent\textbf{Observation 1. Only a few intermediate bands raise the sink attention.}
The most responsive band raises the share of nearly every sink frame and gives the largest net change.
Fast bands mainly move attention among the sink frames, and slow bands leave it almost unchanged (\cref{fig:shift}c).
Which bands respond depends on the cache layout, and with a smaller sink the response moves to other bands (\cref{fig:selection}).

\smallskip
\noindent\textbf{Observation 2. Bands differ in which sink frames they raise.}
A second intermediate band barely changes the total sink attention.
It takes attention from the earliest sink frames and gives it to the later ones, which Deep Sink reads least (\cref{fig:shift}c).
The curves in \cref{fig:shift}a show why the two bands differ.
In the most responsive band, every sink frame starts at a distance where the logit is near its minimum, so moving the sink closer raises the logit of every frame.
In the second band, the logit starts high for the earliest sink frames and low for the latest, and after the move it is the other way around.
We therefore measure the response of each sink frame and not only the total.
When the sink is moved in both bands, its latest frames receive almost as much attention as its earliest one, while the recent frames and the current chunk lose only a little (\cref{fig:response}b).

\subsection{RePhase Forcing}
\label{sec:selection}

These two observations suggest two design choices.
We choose the bands from the measured response of each sink frame, and we move the sink only in these bands.

\smallskip
\noindent\textbf{Offline band selection.}
Which bands should carry the shift?
The temporal scale of the cache tells us where to look, and the model tells us which ones respond.

A band whose half-period $\pi/\omega_j$ is shorter than the sink already spreads the sink frames over a large part of its cycle, and a band whose half-period exceeds the window changes little across it.
In the probes, such bands mainly move attention among the sink frames or change it little (\cref{fig:shift}), and in generation, rephasing only fast or only slow bands stays close to Deep Sink (\cref{sec:ablation}).
We therefore probe only the bands in between,
\begin{equation}
    \mathcal{C}(S,W) = \left\{\, j \;:\; S \le \pi/\omega_j \le W \,\right\}.
    \label{eq:candidates}
\end{equation}
Being at the right scale does not mean being used.
Only some of these candidates respond (Observation~1), and they favor different sink frames (Observation~2).
We therefore measure the response directly.
We rephase one candidate band at a time along a Deep Sink rollout and record $\Delta(j,s)$.
Each band is summarized by a position-weighted score,
\begin{equation}
    g(j) = \frac{\sum_{s=0}^{S-1} w_s\,\Delta(j,s)}{\sum_{s=0}^{S-1} w_s},
    \qquad
    w_s = s,
    \label{eq:score}
\end{equation}
a weighted mean of the response over the sink frames (for $S\geq 2$), in units of attention share, with weights $w_s$ that grow linearly with the frame index.
Among the recent frames, the model attends more to those nearer the current chunk, whereas Deep Sink leaves the sink in the opposite order, with its later frames read least (\cref{fig:response}b).
A linear ramp is the simplest weighting that favors the nearer frames, and in generation these frames also contribute more of the gain (\cref{sec:ablation}).
A band thus scores well when it raises the attention to the sink as a whole or moves it toward the later frames.
We keep every candidate with a clearly positive score,
\begin{equation}
    \mathcal{J} = \left\{\, j\in\mathcal{C} \;:\; g(j)>0,\;\; g(j)\geq \tau \max_{m\in\mathcal{C}} g(m) \,\right\},
    \label{eq:select}
\end{equation}
where $\tau$ sets the threshold relative to the best candidate.

The result is a small set that changes with the cache layout (\cref{fig:selection}).
For small sinks, the probed range holds more bands than the model responds to, and the measurement keeps only those that respond.
The set is chosen once for each cache layout and then used for every video.

\smallskip
\noindent\textbf{Read-time rephasing.}
\label{sec:rephase_op}
During generation, we rotate the cached sink keys in the selected bands (\cref{fig:overview}, right).
For a sink key $\hat{\mathbf{k}}$ encoded at its Deep Sink position, we set
\begin{equation}
    \tilde{k}_j =
    \begin{cases}
        \hat{k}_j\, e^{i\omega_j \delta}, & j\in \mathcal{J},\\
        \hat{k}_j, & \text{otherwise},
    \end{cases}
    \qquad
    \delta = W-S+1-d,
    \label{eq:rephase}
\end{equation}
where $d$ is the target distance between the first frame of the current chunk and the nearest sink frame.
The sink moves as a block: sink frame $s$ is read at distance $d+S-1-s$, so its internal spacing is unchanged.
By \cref{eq:shift}, a band $j\in \mathcal{J}$ then behaves as if the sink were $\delta$ positions closer, while the other bands keep the Deep Sink distance.
The sink thus remains positionally distinct from the recent frames, and the recent frames keep almost all of their attention (\cref{fig:response}b).
A small $d$ places the sink just before the current chunk, and \cref{sec:ablation} studies its value.
The rotation acts at read time only, on the sink keys read in each denoising step once the window rolls, not in the pass that writes the clean chunk.
It is never written back, so the cache keeps its Deep Sink encoding.

\smallskip
\noindent\textbf{Comparison with realignment and sink bias.}
Realigning the cache positions~\citep{yi2025deepforcing,yesiltepe2026infinityrope} moves all bands together and leaves the sink at the far end of the window, where the intermediate bands are close to their trough (\cref{fig:shift}a).
Reinforcing the sink with a constant logit bias~\citep{xu2026recapforcing} scales all sink frames by the same factor, leaving their relative weights unchanged.
Rephasing instead changes the encoded distance of the sink only in the bands that respond.
Its gain in attention is largest for the later sink frames, and since it acts through the query--key product, it still follows the content of the current queries.
 \section{Experiments}
\label{sec:experiments}

We compare RePhase Forcing with training-free methods for long video generation and test it on three backbones (\cref{sec:main_results}), apply its selection rule to other cache layouts (\cref{sec:heldout}), and ablate its components (\cref{sec:ablation}).

\subsection{Setup}
\label{sec:setup}

\noindent\textbf{Implementation details.}
We apply RePhase Forcing to Self Forcing~\citep{huang2025selfforcing}, Causal Forcing~\citep{zhu2026causalforcing}, and LongLive~\citep{yang2025longlive}, all built on Wan2.1-T2V-1.3B~\citep{wan2025}.
Unless stated otherwise, we use the cache layout of Deep Sink, with $S=10$ sink frames in a window of $W=21$ latent frames, and shift the sink as a block so that its nearest frame is at distance $d=1$ from the current chunk.
We select the bands with $\tau=0.2$, which gives $\mathcal{J}=\{3,4\}$ for the main layout on all three backbones, and every $\tau$ from $0.10$ to $0.35$ gives the same set.
More details and ablations are in the supplement.

\smallskip
\noindent\textbf{Evaluation.}
Following Deep Forcing~\citep{yi2025deepforcing}, each method generates one video for each of the 128 MovieGen prompts~\citep{polyak2024moviegen}, at 60\,s and at 240\,s.
We report the seven quality dimensions of VBench-Long~\citep{huang2024vbench,huang2024vbenchpp}, including the dynamic degree (DD), and overall consistency, together with the Quality and Total scores computed from them after VBench normalization.
We also report two long-horizon measures from prior work.
The aesthetic drift of Deep Forcing is the absolute difference in aesthetic quality between the first and the last 5\,s, and \emph{Collapse} follows the sink-collapse measure of LoL~\citep{lu2026lol}, the largest fall-back of a video toward its opening frames, computed on DINOv2~\citep{oquab2024dinov2} features.

\smallskip
\noindent\textbf{Baselines.}
Besides the native backbone, we compare with four training-free methods on Self Forcing, run with their released settings.
Deep Sink~\citep{yi2025deepforcing} is the sink cache of Deep Forcing without Participative Compression and differs from RePhase Forcing only in the rephasing, so it is our direct control.
The others are Deep Forcing~\citep{yi2025deepforcing}, MemRoPE~\citep{kim2026memrope}, and Infinity-RoPE~\citep{yesiltepe2026infinityrope}.

\subsection{Comparison with training-free methods}
\label{sec:main_results}

\begin{table*}[t]
\centering
\caption{\textbf{Comparison with training-free methods} on Self Forcing (VBench-Long, 128 prompts). Collapse follows the sink-collapse measure of LoL~\cite{lu2026lol}, and aesthetic drift follows Deep Forcing~\cite{yi2025deepforcing}.
\hl{firstc}{1st} and \hl{secondc}{2nd}: best and second best per duration; $^\dagger$: the gain in Total over Deep Forcing is significant (95\% prompt-bootstrap interval).}
\label{tab:main}
\scriptsize
\setlength{\tabcolsep}{2.7pt}
\begin{tabular}{l|cccccccc|cc|cc}
\toprule
Method & \begin{tabular}[b]{@{}c@{}}Subject\\consist.$\uparrow$\end{tabular} & \begin{tabular}[b]{@{}c@{}}Backgr.\\consist.$\uparrow$\end{tabular} & \begin{tabular}[b]{@{}c@{}}Temporal\\flicker.$\uparrow$\end{tabular} & \begin{tabular}[b]{@{}c@{}}Motion\\smooth.$\uparrow$\end{tabular} & \begin{tabular}[b]{@{}c@{}}Dynamic\\degree$\uparrow$\end{tabular} & \begin{tabular}[b]{@{}c@{}}Aesthetic\\quality$\uparrow$\end{tabular} & \begin{tabular}[b]{@{}c@{}}Imaging\\quality$\uparrow$\end{tabular} & \begin{tabular}[b]{@{}c@{}}Overall\\consist.$\uparrow$\end{tabular} & \begin{tabular}[b]{@{}c@{}}Quality$\uparrow$\end{tabular} & \begin{tabular}[b]{@{}c@{}}Total$\uparrow$\end{tabular} & \begin{tabular}[b]{@{}c@{}}Collapse$\downarrow$\end{tabular} & \begin{tabular}[b]{@{}c@{}}Aesthetic\\drift$\downarrow$\end{tabular} \\
\midrule
\multicolumn{13}{c}{\emph{60\,s}} \\
\midrule
Self Forcing~\cite{huang2025selfforcing} & 96.85 & \second{96.34} & \first{97.65} & \first{98.31} & 31.25 & 56.38 & 66.61 & 20.42 & 79.80 & 75.06 & \second{0.216} & 0.134 \\
Deep Sink~\cite{yi2025deepforcing} & 96.74 & 96.21 & 96.79 & 98.20 & 51.98 & 58.31 & 67.93 & 22.46 & 81.43 & 77.49 & 0.311 & 0.072 \\
Infinity-RoPE~\cite{yesiltepe2026infinityrope} & 96.70 & 95.98 & 96.17 & 97.80 & 53.20 & 57.63 & \first{69.31} & 22.51 & 81.11 & 77.25 & 0.315 & 0.075 \\
MemRoPE~\cite{kim2026memrope} & \second{96.89} & 96.17 & 96.66 & 98.17 & 56.30 & 58.57 & 68.35 & \second{23.26} & 81.82 & 78.23 & 0.316 & 0.068 \\
Deep Forcing~\cite{yi2025deepforcing} & 96.88 & 96.22 & 96.41 & 97.98 & \first{61.21} & \second{59.96} & 67.78 & 23.01 & \second{82.12} & \second{78.34} & 0.292 & \second{0.043} \\
\textbf{RePhase Forcing (ours)} & \first{97.66} & \first{96.88} & \second{96.99} & \second{98.25} & \second{60.13} & \first{61.63} & \second{68.69} & \first{24.31} & \first{83.10} & \first{79.84}$^\dagger$ & \first{0.199} & \first{0.021} \\
\midrule
\multicolumn{13}{c}{\emph{240\,s}} \\
\midrule
Self Forcing~\cite{huang2025selfforcing} & 96.12 & \second{96.35} & \first{97.99} & \first{98.39} & 21.39 & 46.36 & 59.10 & 14.01 & 76.40 & 68.82 & \second{0.384} & 0.249 \\
Deep Sink~\cite{yi2025deepforcing} & 96.55 & 96.03 & 96.75 & 98.07 & 53.40 & 55.94 & 66.39 & 21.28 & 80.79 & 76.32 & 0.459 & 0.095 \\
Infinity-RoPE~\cite{yesiltepe2026infinityrope} & 96.45 & 95.77 & 96.06 & 97.69 & 54.48 & 56.07 & \second{68.93} & 21.65 & 80.71 & 76.47 & 0.507 & 0.086 \\
MemRoPE~\cite{kim2026memrope} & 96.64 & 95.99 & 96.46 & 98.08 & 52.41 & 56.05 & 67.84 & 21.63 & 80.84 & 76.55 & 0.505 & 0.090 \\
Deep Forcing~\cite{yi2025deepforcing} & \second{96.71} & 96.06 & 96.24 & 97.79 & \first{66.19} & \second{59.10} & 67.72 & \second{22.66} & \second{82.13} & \second{78.16} & 0.412 & \second{0.045} \\
\textbf{RePhase Forcing (ours)} & \first{97.69} & \first{96.86} & \second{97.09} & \second{98.29} & \second{59.00} & \first{61.08} & \first{68.95} & \first{24.18} & \first{83.03} & \first{79.71}$^\dagger$ & \first{0.252} & \first{0.021} \\
\bottomrule
\end{tabular}
\end{table*}
 \begin{table}[t]
\centering
\caption{\textbf{RePhase Forcing on different backbones} (60\,s, 128 prompts).
Each backbone is run natively, with Deep Sink, and with RePhase Forcing, the last two in the same cache layout. Per backbone, best in bold and second best underlined.}
\label{tab:backbones}
\scriptsize
\setlength{\tabcolsep}{3pt}
\begin{tabular}{l ccccc}
\toprule
Method & \begin{tabular}[b]{@{}c@{}}Subject\\consist.$\uparrow$\end{tabular} & \begin{tabular}[b]{@{}c@{}}Aesthetic\\quality$\uparrow$\end{tabular} & DD$\uparrow$ & Quality$\uparrow$ & Total$\uparrow$ \\
\midrule
Self Forcing~\cite{huang2025selfforcing} & \underline{96.85} & 56.38 & 31.25 & 79.80 & 75.06 \\
\quad + Deep Sink & 96.74 & \underline{58.31} & \underline{51.98} & \underline{81.43} & \underline{77.49} \\
\quad + \textbf{RePhase Forcing} & \textbf{97.66} & \textbf{61.63} & \textbf{60.13} & \textbf{83.10} & \textbf{79.84} \\
\midrule
Causal Forcing~\cite{zhu2026causalforcing} & 95.08 & 51.36 & 61.21 & 78.23 & 72.28 \\
\quad + Deep Sink & \underline{95.48} & \underline{56.37} & \underline{74.58} & \underline{80.84} & \underline{75.99} \\
\quad + \textbf{RePhase Forcing} & \textbf{95.55} & \textbf{58.37} & \textbf{84.86} & \textbf{81.41} & \textbf{77.65} \\
\midrule
LongLive~\cite{yang2025longlive} & \underline{97.75} & \underline{61.42} & 43.51 & \underline{82.32} & \underline{79.10} \\
\quad + Deep Sink & 97.45 & 60.16 & \textbf{49.78} & 82.20 & 78.63 \\
\quad + \textbf{RePhase Forcing} & \textbf{98.40} & \textbf{62.22} & \underline{46.17} & \textbf{83.08} & \textbf{79.68} \\
\bottomrule
\end{tabular}
\end{table}
 
\noindent\textbf{Quantitative results.}
\Cref{tab:main} summarizes the comparison on Self Forcing.
RePhase Forcing achieves the highest Total at both lengths, and its gain over the strongest baseline, Deep Forcing, is significant in both.
While leading in subject and background consistency, aesthetic quality, and overall consistency, it remains dynamic, with a DD second only to that of Deep Forcing.
Its aesthetic drift and Collapse are the lowest at both lengths, and the drift does not grow from 60\,s to 240\,s.
We attribute these gains to how the sink is read.
Deep Sink keeps the same frames in the same cache, yet RePhase Forcing improves on it across these measures.
The same comparison on LongLive (supplement) again places RePhase Forcing first in Total.

\begin{figure}[t]
    \centering
    \includegraphics[width=\linewidth]{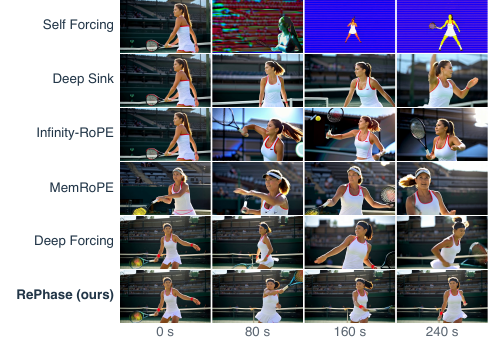}
    \caption{\textbf{Qualitative comparison at 240\,s} (Self Forcing; prompt: ``A woman serving a powerful shot in a game of tennis'').
    Native Self Forcing breaks down, and the other baselines drift to close-ups and other framings of the player.
    RePhase Forcing keeps the framing, player, and court while her pose changes.}
    \label{fig:qualitative}
\end{figure}

\smallskip
\noindent\textbf{Qualitative results.}
\Cref{fig:qualitative} follows one prompt over 240\,s.
Native Self Forcing breaks down within the first minute, and Deep Sink, Infinity-RoPE, and MemRoPE drift to close-ups of the player under a different framing and lighting.
Deep Forcing holds the scene longer but moves closer to the player by 160\,s.
RePhase Forcing keeps the full-body framing, the player, and the court while her pose keeps changing.

\smallskip
\noindent\textbf{Other backbones.}
\Cref{tab:backbones} applies RePhase Forcing to three backbones without changing the method.
Self Forcing and Causal Forcing are trained without a sink, whereas LongLive is trained with one.
On Causal Forcing, as on Self Forcing, Deep Sink improves on the native model and RePhase Forcing improves further in Quality, Total, and DD.
LongLive shows most clearly that keeping the opening frames is not enough.
Adding Deep Sink to it lowers Total below the native model, whereas RePhase Forcing raises it.

\subsection{Different cache layouts}
\label{sec:heldout}

\begin{figure*}[t]
    \centering
    \includegraphics[width=0.85\linewidth]{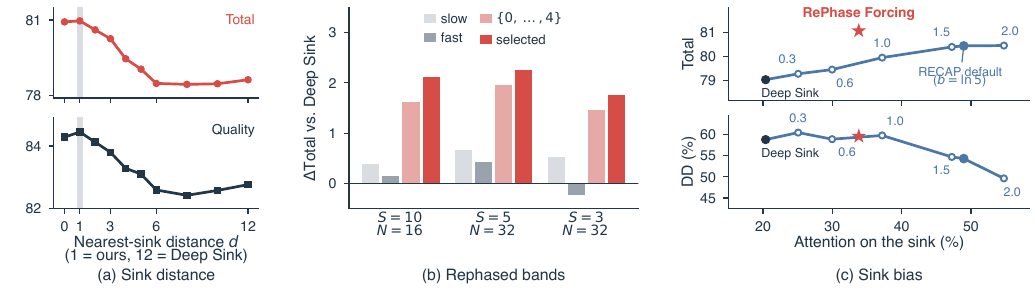}
    \caption{\textbf{Sink distance, rephased bands, and sink bias} (Self Forcing, $W=21$, 60\,s).
    (a)~Total and Quality against the distance $d$ of the nearest sink frame (32 prompts; $d=1$ is RePhase Forcing, $d=12$ is Deep Sink).
    (b)~Gain in Total over Deep Sink when rephasing slow bands, fast bands, bands 0--4, or the selected set, for three sink sizes ($N$ prompts each).
    (c)~Total and DD against the attention on the sink under a constant sink bias (32 prompts). The filled point is the default strength of RECAP-Forcing~\citep{xu2026recapforcing}, and the star is RePhase Forcing.}
    \label{fig:ablation}
\end{figure*}
 \begin{table}[t]
\centering
\caption{\textbf{Different cache layouts} (Self Forcing, 60\,s, 16 prompts).
For each layout $S/W$, RePhase Forcing rephases the set $\mathcal{J}$ selected for that layout.}
\label{tab:heldout}
\scriptsize
\setlength{\tabcolsep}{5pt}
\begin{tabular}{cl cc cc}
\toprule
 & & \multicolumn{2}{c}{Deep Sink} & \multicolumn{2}{c}{\textbf{RePhase Forcing}} \\
\cmidrule(lr){3-4}\cmidrule(lr){5-6}
$S/W$ & $\mathcal{J}$ & DD$\uparrow$ & Total$\uparrow$ & DD$\uparrow$ & Total$\uparrow$ \\
\midrule
10/15 & $\{3\}$ & 68.2 & 79.82 & \textbf{74.4} & \textbf{80.73} \\
8/21 & $\{3,4\}$ & 58.2 & 79.86 & \textbf{67.8} & \textbf{80.41} \\
3/21 & $\{2,4\}$ & 62.5 & 78.88 & \textbf{82.0} & \textbf{80.93} \\
10/27 & $\{4\}$ & 71.5 & 80.22 & \textbf{76.2} & \textbf{80.49} \\
\bottomrule
\end{tabular}
\end{table}
 \noindent\textbf{Other layouts.}
The selection rule has no layout-specific parameter, so we apply it unchanged to four further layouts on Self Forcing (\cref{tab:heldout}).
Each layout receives its own set, from $\{3\}$ for a short window to $\{2,4\}$ for a 3-frame sink, and in every layout RePhase Forcing raises both DD and Total over Deep Sink.
With $S=10$ and $W=15$, it still exceeds Deep Forcing in Total on the full benchmark at 60\,s, at the same DD.

\smallskip
\noindent\textbf{Measured versus fixed band sets.}
The scale of the cache narrows the search, but the measurement picks the bands.
With a 3-frame sink, five bands lie in the probed range and the model responds in two of them (\cref{fig:selection}).
Against this selected pair, rephasing all five lowers Total, as does reusing the pair selected for $S=10$ or all 22 bands.

\begin{table}[t]
\centering
\caption{\textbf{Ablation study} on Self Forcing at 60\,s ($S{=}10$, $W{=}21$, 128 prompts). Best in bold, second best underlined.}
\label{tab:ablation}
\scriptsize
\setlength{\tabcolsep}{6pt}
\begin{tabular}{l ccc}
\toprule
Condition & Total$\uparrow$ & Quality$\uparrow$ & DD$\uparrow$ \\
\midrule
Deep Sink & 77.49 & 81.43 & 52.0 \\
\textbf{RePhase Forcing} ($\{3,4\}$, $d{=}1$) & \textbf{79.84} & \textbf{83.10} & 60.1 \\
\midrule
\multicolumn{4}{l}{\emph{Rephased bands}} \\
\quad fast $\{0,1,2\}$ & 77.65 & 81.43 & 54.5 \\
\quad slow $\{6,\dots,21\}$ & 77.96 & 81.70 & 51.1 \\
\quad band 3 only & 78.21 & 81.91 & \textbf{64.6} \\
\quad band 4 only & 79.26 & \underline{82.66} & 51.7 \\
\quad all 22 bands & \underline{79.42} & 82.48 & \underline{60.7} \\
\bottomrule
\end{tabular}
\end{table}
 \subsection{Ablation study}
\label{sec:ablation}

We ablate RePhase Forcing on Self Forcing at 60\,s in the main layout (\cref{tab:ablation}, \cref{fig:ablation}).

\smallskip
\noindent\textbf{Constant sink bias.}
A simpler way to read the sink more is to add a constant bias $b$ to the logits of all sink keys, the sink reinforcement of RECAP-Forcing~\citep{xu2026recapforcing}.
As the bias grows, the sink receives more attention, but Total saturates below that of RePhase Forcing and DD falls (\cref{fig:ablation}c).
At the default strength of RECAP-Forcing, the sink receives more attention than under RePhase Forcing, yet both Total and DD are lower.
A fixed bias scales all sink frames by the same factor, whereas rephasing raises the later sink frames according to the current queries.

\smallskip
\noindent\textbf{Rephased bands.}
Rephasing only fast or only slow bands leaves the video close to Deep Sink (\cref{tab:ablation}), and the same holds for sinks of 5 and 3 frames (\cref{fig:ablation}b).
Each selected band alone gives only part of the gain, and the two are complementary.
Together they outperform either band alone in both Quality and Total.
This also supports the position weights of \cref{eq:score}, since with equal weights the score would keep band~4 alone.
Rephasing all 22 bands lowers both Quality and Total, and the two selected bands alone outperform the other twenty together.

\smallskip
\noindent\textbf{Sink position.}
Total and Quality peak at $d=1$ and fall steadily as the sink moves away, with little of the gain over Deep Sink left at $d=6$ (\cref{fig:ablation}a).
Moving the sink to $d=0$ brings no further gain, so we use $d=1$, the nearest position before the current chunk.

\smallskip
\noindent\textbf{Sink frames.}
The later sink frames contribute more than the earlier ones.
Rephasing only the five latest sink frames gains about twice as much Total over Deep Sink as rephasing only the five earliest, and when the sink keeps the same total attention but its frames receive it in reversed order, Total drops markedly (supplement).
 \section{Conclusion}
\label{sec:conclusion}
\label{sec:cost}

We introduced RePhase Forcing, a training-free framework that lets autoregressive video diffusion read the opening frames kept in its sink cache.
It rotates the cached sink keys in a few temporal bands at read time, at negligible cost, and selects these bands for each cache layout from the model's own attention responses.
On Self Forcing, it achieves the highest VBench-Long Total among training-free methods for both minute-long and multi-minute videos, and it improves Causal Forcing and LongLive without modification.
These results show that in long video generation, how the model reads its cache matters as much as what it keeps.

\smallskip
\noindent\textbf{Limitations.}
RePhase Forcing inherits the capacity and biases of its pretrained backbone, and it applies one set of bands to all layers and heads; selecting bands for individual heads is left for future work.
 \section*{LLM Usage Statement}

We used LLM-based assistants in both the research and the writing of this paper: Claude Code (Anthropic Claude models) and OpenAI Codex (OpenAI GPT models) as coding and writing assistants.
The authors take full responsibility for the entire content of this paper. {
    \small
    \bibliographystyle{ieeenat_fullname}

}

\clearpage
\maketitlesupplementary
\appendix

\providecommand{\mainfig}[1]{\cref{#1}}
\providecommand{\maintab}[1]{\cref{#1}}

\noindent This supplement gives implementation details (\cref{sec:supp_details}), the evaluation protocol (\cref{sec:supp_eval}), additional quantitative results (\cref{sec:supp_quant}), a user study (\cref{sec:supp_user}), additional ablations (\cref{sec:supp_ablation}), the inference cost (\cref{sec:supp_cost}), a closer look at how the videos change over long rollouts (\cref{sec:supp_change}), additional qualitative results (\cref{sec:supp_qualitative}), and limitations (\cref{sec:supp_limitations}).

\section{Implementation details}
\label{sec:supp_details}

\noindent\textbf{Generation.}
The 60\,s setting generates 252 latent frames, decoded to 1005 frames (62.8\,s at 16\,fps).
The 240\,s setting generates 963 latent frames, decoded to 3849 frames, of which the first 3840 are kept.
Deep Sink, Deep Forcing, and RePhase Forcing use $S=10$ and $W=21$ on every backbone, and Deep Forcing adds Participative Compression.
The native rows of Self Forcing and Causal Forcing use a sliding window of 21 latent frames without a sink, and the native row of LongLive uses its released cache.
MemRoPE and Infinity-RoPE run with their released settings.
RePhase Forcing rephases bands $\{3,4\}$ to $d=1$ in the four denoising calls of every chunk once the window has rolled.

\smallskip
\noindent\textbf{Band selection.}
For each cache layout $(S,W)$ we roll out Deep Sink on MovieGen prompts and probe the attention at four positions along each rollout.
At each state, the keys of one temporal band are rephased to $d=1$ and the attention of the current chunk is recomputed with the softmax over all visible keys.
The share of a sink frame sums the attention weights of its spatial keys, averaged over all 30 layers and 12 heads, the three query frames of the chunk, the denoising steps, and sampled spatial queries.
No video is generated for a candidate band, and no video-quality score enters the selection.
Probing 32 held-out MovieGen prompts selects the same set in every layout (\cref{sec:supp_quant}).
\Cref{alg:rephase} summarizes offline band selection and read-time rephasing.

\begin{algorithm}[!t]
\caption{\textbf{RePhase Forcing} (training-free).}
\label{alg:rephase}
\footnotesize
\begin{algorithmic}[1]
\Require Pretrained backbone with temporal frequencies $\{\omega_j\}_{j=0}^{21}$; cache layout $(S,W)$; threshold $\tau$ ($0.2$); target distance $d$ ($1$).
\Statex \textbf{Stage 1: Offline band selection} \Comment{once per layout $(S,W)$}
\State $\mathcal{C}(S,W) \gets \{j : S \le \pi/\omega_j \le W\}$; \; $\delta_1 \gets W - S$
\State Roll out Deep Sink on probe prompts and record attention states.
\For{$j \in \mathcal{C}(S,W)$}
    \State Rephase sink keys in band $j$ by $e^{i\omega_j \delta_1}$; recompute attention.
    \State Record mean sink share change $\Delta(j,s)$ for $s=0,\dots,S{-}1$.
    \State $g(j) \gets \big(\sum_{s=0}^{S-1} s\,\Delta(j,s)\big) / \big(\sum_{s=0}^{S-1} s\big)$
\EndFor
\State $\mathcal{J} \gets \{j \in \mathcal{C}(S,W) : g(j) > 0 \text{ and } g(j) \ge \tau \max_{m \in \mathcal{C}} g(m)\}$
\Statex \textbf{Stage 2: Read-time rephasing} \Comment{during rollout, once window rolls}
\State $\delta \gets W - S + 1 - d$; \; precompute $\{e^{i\omega_j \delta}\}_{j \in \mathcal{J}}$.
\For{each generated chunk}
    \For{each denoising step}
        \State Read cached keys; for sink keys $\hat{\mathbf{k}}$, set $\tilde{k}_j \gets \hat{k}_j e^{i\omega_j \delta}$ for $j \in \mathcal{J}$ and $\tilde{k}_j \gets \hat{k}_j$ otherwise (cache unchanged).
        \State Compute attention using $\tilde{\mathbf{k}}$ for sink frames.
    \EndFor
    \State Write clean chunk into Deep Sink cache without rephasing.
\EndFor
\end{algorithmic}
\end{algorithm}

\smallskip
\noindent\textbf{Analysis figures.}
The logit probe in panel~(a) of \mainfig{fig:shift} pairs the query of the first query frame with the sink keys at the same spatial location.
The keys are re-encoded at every distance with their content unchanged, and the temporal logit of each band is recorded and averaged over rollout positions, layers, heads, and prompts.
Panel~(b) reports the change of this curve when sink frame $s$ moves from its Deep Sink distance $W-s$ to its rephased distance $S-s$, averaged over the sink frames with equal weights or with the weights $w_s$ of the score.

\section{Evaluation protocol}
\label{sec:supp_eval}

All methods generate from the same extended prompts with one seed.
Text-dependent VBench-Long scores use the first 100 characters of the original prompt.
Quality is the weighted mean of the seven quality dimensions after the official VBench normalization, with the official weights ($0.5$ for the dynamic degree and $1$ for the others).
Total combines Quality and the normalized overall consistency with the official weights of $4$ and $1$.
Aesthetic drift follows Deep Forcing~\citep{yi2025deepforcing}: aesthetic quality is the VBench predictor averaged over the frames of a 5\,s window, and the drift is the absolute difference between the last and the first window of the same video.
Collapse follows LoL~\citep{lu2026lol} and is computed on DINOv2~\citep{oquab2024dinov2} embeddings of frames sampled at 8\,fps.
With $c(t)$ the cosine distance of frame $t$ to the mean embedding of the first 2\,s, Collapse $=\max_{t\geq 10\,\mathrm{s}}\big[\max_{t'\leq t} c(t')-c(t)\big]$.

\section{Additional quantitative results}
\label{sec:supp_quant}
\begin{table*}[t]
\centering
\caption{\textbf{Comparison with training-free methods on LongLive}~\cite{yang2025longlive} (60\,s). Protocol, columns, and marks as in \maintab{tab:main}.}
\label{tab:supp_longlive}
\scriptsize
\setlength{\tabcolsep}{2.7pt}
\begin{tabular}{l|cccccccc|cc|cc}
\toprule
Method & \begin{tabular}[b]{@{}c@{}}Subject\\consist.$\uparrow$\end{tabular} & \begin{tabular}[b]{@{}c@{}}Backgr.\\consist.$\uparrow$\end{tabular} & \begin{tabular}[b]{@{}c@{}}Temporal\\flicker.$\uparrow$\end{tabular} & \begin{tabular}[b]{@{}c@{}}Motion\\smooth.$\uparrow$\end{tabular} & \begin{tabular}[b]{@{}c@{}}Dynamic\\degree$\uparrow$\end{tabular} & \begin{tabular}[b]{@{}c@{}}Aesthetic\\quality$\uparrow$\end{tabular} & \begin{tabular}[b]{@{}c@{}}Imaging\\quality$\uparrow$\end{tabular} & \begin{tabular}[b]{@{}c@{}}Overall\\consist.$\uparrow$\end{tabular} & \begin{tabular}[b]{@{}c@{}}Quality$\uparrow$\end{tabular} & \begin{tabular}[b]{@{}c@{}}Total$\uparrow$\end{tabular} & \begin{tabular}[b]{@{}c@{}}Collapse$\downarrow$\end{tabular} & \begin{tabular}[b]{@{}c@{}}Aesthetic\\drift$\downarrow$\end{tabular} \\
\midrule
LongLive & 97.75 & \second{96.77} & \second{97.66} & \second{98.76} & 43.51 & \second{61.42} & 68.59 & \first{24.11} & 82.32 & \second{79.10} & 0.289 & \second{0.028} \\
Deep Sink & 97.45 & 96.59 & 97.35 & 98.75 & \second{49.78} & 60.16 & 67.39 & 23.42 & 82.20 & 78.63 & 0.259 & 0.050 \\
Infinity-RoPE & \second{97.83} & 96.69 & 97.25 & 98.64 & 39.18 & 60.91 & \first{70.22} & 23.35 & 81.92 & 78.37 & 0.224 & 0.042 \\
MemRoPE & 97.72 & 96.74 & 97.43 & 98.71 & 44.34 & 60.71 & 68.79 & 23.33 & 82.16 & 78.55 & \second{0.216} & 0.043 \\
Deep Forcing & 97.70 & \second{96.77} & 97.33 & 98.64 & \first{51.61} & 61.31 & 68.53 & 23.45 & \second{82.70} & 79.05 & 0.221 & 0.032 \\
\textbf{RePhase Forcing (ours)} & \first{98.40} & \first{97.34} & \first{97.93} & \first{98.79} & 46.17 & \first{62.22} & \second{69.06} & \second{24.07} & \first{83.08} & \first{79.68}$^\dagger$ & \first{0.126} & \first{0.017} \\
\bottomrule
\end{tabular}
\end{table*}
 
\noindent\textbf{LongLive.}
\Cref{tab:supp_longlive} repeats the comparison of \maintab{tab:main} on LongLive~\citep{yang2025longlive} at 60\,s, with all methods run as on Self Forcing.
RePhase Forcing again achieves the highest Total.
It is also best in subject consistency, background consistency, temporal flickering, motion smoothness, and aesthetic quality, and it has the lowest Collapse and aesthetic drift.

\smallskip
\noindent\textbf{Selected sets.}
\Cref{tab:supp_sets} lists the candidates $\mathcal{C}$ and the selected sets $\mathcal{J}$ for 15 cache layouts on Self Forcing.
The set follows the layout, and small sinks can keep a fast band, so the rule does not simply exclude fast bands.
The same selection on LongLive and on Causal Forcing at $S=10$, $W=21$ gives the same candidates and the same set $\{3,4\}$, with band~3 scoring $63\%$ and $65\%$ of band~4.
The responses resemble those on Self Forcing: band~4 raises the attention to the sink as a whole, and band~3 moves it from the earliest sink frames to the latest.

\begin{table}[!htb]
\centering
\caption{\textbf{Selected sets for different cache layouts} (Self Forcing, $\tau=0.2$).}
\label{tab:supp_sets}
\footnotesize
\setlength{\tabcolsep}{3.5pt}
\begin{tabular}{cc l l @{\hspace{10pt}} cc l l}
\toprule
$S$ & $W$ & $\mathcal{C}$ & $\mathcal{J}$ & $S$ & $W$ & $\mathcal{C}$ & $\mathcal{J}$ \\
\midrule
10 & 15 & $\{3\}$ & $\{3\}$ & 3 & 15 & $\{0,\dots,3\}$ & $\{1,3\}$ \\
10 & 21 & $\{3,4\}$ & $\{3,4\}$ & 3 & 21 & $\{0,\dots,4\}$ & $\{2,4\}$ \\
10 & 27 & $\{3,4,5\}$ & $\{4\}$ & 3 & 27 & $\{0,\dots,5\}$ & $\{1,\dots,5\}$ \\
8 & 15 & $\{3\}$ & $\{3\}$ & 2 & 15 & $\{0,\dots,3\}$ & $\{1,3\}$ \\
8 & 21 & $\{3,4\}$ & $\{3,4\}$ & 2 & 21 & $\{0,\dots,4\}$ & $\{2,4\}$ \\
8 & 27 & $\{3,4,5\}$ & $\{4,5\}$ & 2 & 27 & $\{0,\dots,5\}$ & $\{1,3,4,5\}$ \\
5 & 15 & $\{2,3\}$ & $\{3\}$ & & & & \\
5 & 21 & $\{2,3,4\}$ & $\{2,4\}$ & & & & \\
5 & 27 & $\{2,\dots,5\}$ & $\{4,5\}$ & & & & \\
\bottomrule
\end{tabular}
\end{table}

\smallskip
\noindent\textbf{Selection stability on held-out prompts.}
To test whether band selection depends on the calibration prompts, we rerun the probe on 32 held-out MovieGen prompts across all 15 Self Forcing layouts in \cref{tab:supp_sets} and LongLive at $S=10$, $W=21$.
All 16 layouts recover the exact same selected set $\mathcal{J}$ as the original calibration prompts.
Across 2{,}000 prompt-level bootstrap resamples, the exact-set agreement rate is $100\%$ on 15 of the 16 layouts and $98.3\%$ on Self Forcing $S=5$, $W=27$ (where $1.7\%$ of resamples also include band~2).

\begin{figure*}[!t]
    \centering
    \includegraphics[width=\textwidth]{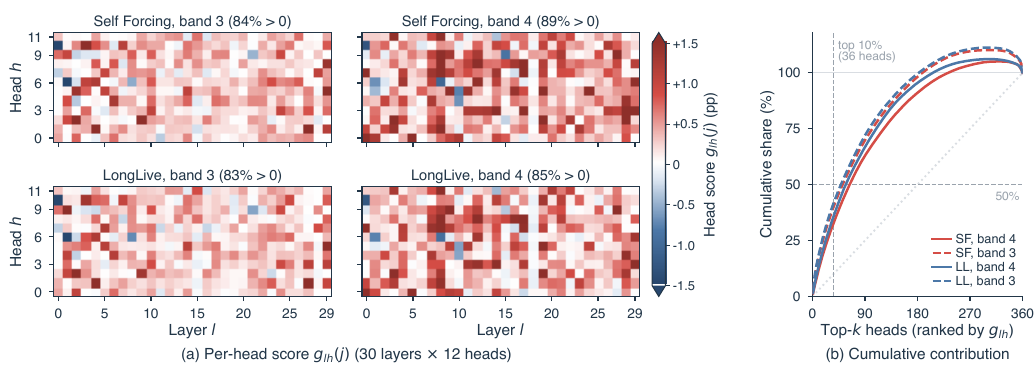}
    \caption{\textbf{Per-layer, per-head response of the selected bands} ($S=10$, $W=21$, 32 held-out MovieGen prompts, 30 layers $\times$ 12 heads).
    (a)~Head score $g_{lh}(j)$ in percentage points (pp) of position-weighted sink-frame attention-share change when rephasing band $j\in\{3,4\}$ to $d=1$ on Self Forcing (top) and LongLive (bottom); color scale is symmetric around zero and clipped at $\pm 1.5$\,pp.
    The majority of heads are positive across depth ($84\%$ and $89\%$ on Self Forcing; $83\%$ and $85\%$ on LongLive).
    (b)~Cumulative share of the signed sum $\sum_{l,h} g_{lh}(j)$ when adding heads in descending order of $g_{lh}(j)$ (curves exceed $100\%$ before returning to $100\%$ due to the small share of negative heads).
    Reaching $50\%$ of the total requires 49--64 heads and the top $10\%$ (36 heads) account for $33\%$--$42\%$, showing that the response is broadly distributed rather than concentrated in a few outlier heads.}
    \label{fig:e3_layer_head}
\end{figure*}

\smallskip
\noindent\textbf{Response across layers and heads.}
RePhase Forcing applies one shared band set $\mathcal{J}$ to all 30 layers and 12 heads (360 heads in total).
\Cref{fig:e3_layer_head} decomposes the held-out score $g(j)$ into per-head scores $g_{lh}(j)$ (in percentage points of sink-frame attention share, whose mean over the 360 heads equals $g(j)$) for the selected bands at $S=10$, $W=21$.
The positive response is widely distributed across depth and heads rather than driven by a few outlier heads: $84\%$ and $89\%$ of heads are positive for bands~3 and~4 on Self Forcing ($83\%$ and $85\%$ on LongLive), with 29--30 of the 30 layers having a positive layer sum and no single layer contributing more than $8\%$ of the total.
Reaching half of the signed sum requires 52 and 64 heads on Self Forcing (49 and 57 on LongLive), and the top $10\%$ of heads (36 heads) account for $40\%$ and $33\%$ of the total ($42\%$ and $36\%$ on LongLive).
Moreover, the 360-head patterns align closely between Self Forcing and LongLive (Pearson $r=0.925$ for band~3 and $0.936$ for band~4), and across all 33 selected layout--band pairs in the 16-layout sweep, the median share of positive heads is $87\%$ (range $63\%$--$94\%$).
This broad head-level agreement explains why a single shared band set works well without per-head selection.

\smallskip
\noindent\textbf{Position weights.}
\Cref{tab:supp_weights} recomputes the selected set with other weightings of the sink frames ($W=21$).
For $S=10$ every weighting that favors the later frames returns the same set, and only equal weights drop band~3.
For a three-frame sink the set does not depend on the weights.
For the main layout, the selection thus depends on the preference for later sink frames and not on the exact shape of the ramp.

\begin{table}[!htb]
\centering
\caption{\textbf{Selected set under different position weights} ($W=21$; $w_s$ before normalization).}
\label{tab:supp_weights}
\footnotesize
\setlength{\tabcolsep}{5pt}
\begin{tabular}{l cccc}
\toprule
Weights $w_s\propto$ & $S=10$ & $S=8$ & $S=5$ & $S=3$ \\
\midrule
$1$ (equal) & $\{4\}$ & $\{4\}$ & $\{2,4\}$ & $\{2,4\}$ \\
$s+1$ & $\{3,4\}$ & $\{4\}$ & $\{2,4\}$ & $\{2,4\}$ \\
$\sqrt{s}$ & $\{3,4\}$ & $\{4\}$ & $\{2,4\}$ & $\{2,4\}$ \\
$s$ (linear, ours) & $\{3,4\}$ & $\{3,4\}$ & $\{2,4\}$ & $\{2,4\}$ \\
$s^2$ & $\{3,4\}$ & $\{3,4\}$ & $\{2,4\}$ & $\{2,4\}$ \\
later half only & $\{3,4\}$ & $\{3,4\}$ & $\{2,4\}$ & $\{2,4\}$ \\
last frame only & $\{3,4\}$ & $\{3,4\}$ & $\{4\}$ & $\{2,4\}$ \\
\bottomrule
\end{tabular}
\end{table}

\smallskip
\noindent\textbf{A shorter window.}
With $S=10$ and $W=15$ the rule selects band~3 alone (\cref{tab:supp_sets}).
On the full benchmark at 60\,s, this layout reaches a Total of $79.00$ against $78.34$ for Deep Forcing, at a DD of $61.5$ against $61.2$.

\section{User study}
\label{sec:supp_user}
\newcommand{\usParticipants}{16}
\newcommand{\usPairs}{256}
 
We conduct a user study following the two-alternative forced choice (2AFC) protocol of Deep Forcing~\citep{yi2025deepforcing}.
Each pair displays two silent 60\,s videos ($832{\times}480$ at 16\,fps) generated on Self Forcing from the same prompt, one by RePhase Forcing and one by a baseline, taken from the videos of \maintab{tab:main}.
For every pair, participants must choose Video~A or Video~B (with no tie option) on the four questions of Deep Forcing: which video keeps more consistent color and exposure, which shows more dynamic and varied motion, which keeps the main subject more consistent, and which looks more realistic, natural, and of higher quality overall.
Each participant judges 16 pairs across 16 distinct benchmark prompts, four against each of native Self Forcing, Infinity-RoPE, MemRoPE, and Deep Forcing.
The 16 prompts are partitioned into four groups of four, and a $4{\times}4$ Latin square rotates the baseline paired with each group across four conditions so that every participant sees each prompt once.
Pair presentation order is randomized independently per participant, and left--right (A/B) assignment is randomized with exact per-participant side balance (eight pairs with RePhase Forcing on the left and eight on the right).
Methods are unnamed and served under opaque randomized identifiers with container metadata stripped.
All 80 clips are uniformly re-encoded with identical H.264 settings (keeping the native resolution and 16\,fps frame rate; SSIM $\ge 0.957$ against the source clips) and played synchronously side-by-side in a browser interface with shared play/pause, seek, and fullscreen controls so participants can freely pause, scrub, and rewatch.
With \usParticipants{} participants, this yields \usPairs{} pairwise comparisons.

\begin{figure*}[!t]
    \centering
    \includegraphics[width=0.82\textwidth]{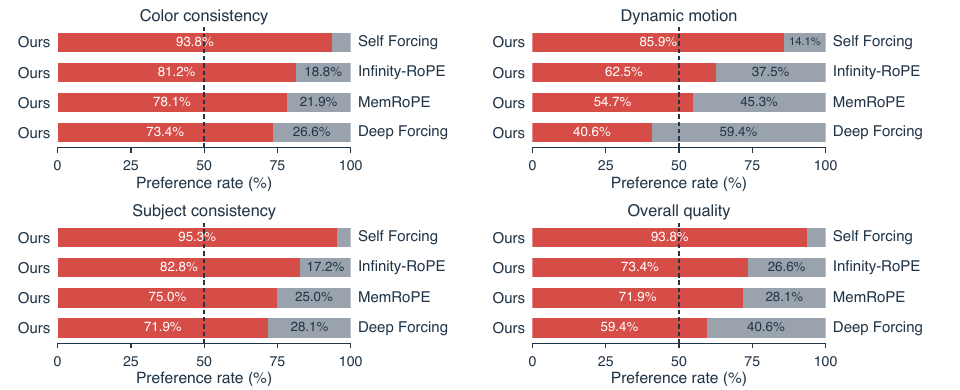}
    \caption{\textbf{User study} (Self Forcing, 60\,s, \usParticipants{} participants, \usPairs{} pairs).
    Each bar gives the percentage of votes for RePhase Forcing (red) and for the baseline (gray) in pairwise comparisons.}
    \label{fig:user_study}
\end{figure*}

\Cref{tab:user_study,fig:user_study} report the share of votes for each baseline and question.
Participants prefer RePhase Forcing over every baseline in color consistency, subject consistency, and overall quality, with the clearest margins against native Self Forcing and Infinity-RoPE.

\begin{table}[!htb]
\centering
\caption{\textbf{User study} (Self Forcing, 60\,s, \usParticipants{} participants, \usPairs{} pairs).
Percentage of votes preferring RePhase Forcing over each baseline on the four questions of Deep Forcing~\citep{yi2025deepforcing}: color consistency, dynamic motion, subject consistency, and overall quality.}
\label{tab:user_study}
\footnotesize
\setlength{\tabcolsep}{5pt}
\begin{tabular}{l cccc}
\toprule
RePhase Forcing vs. & Color & Dynamic & Subject & Overall \\
\midrule
Self Forcing & 93.8\% & 85.9\% & 95.3\% & 93.8\% \\
Infinity-RoPE & 81.2\% & 62.5\% & 82.8\% & 73.4\% \\
MemRoPE & 78.1\% & 54.7\% & 75.0\% & 71.9\% \\
Deep Forcing & 73.4\% & 40.6\% & 71.9\% & 59.4\% \\
\bottomrule
\end{tabular}
\end{table}
 
\section{Additional ablations}
\label{sec:supp_ablation}

All ablations use Self Forcing at 60\,s with $W=21$.

\smallskip
\noindent\textbf{Sink reinforcement.}
\Cref{tab:supp_bias} gives the strength sweep behind the sink-bias panel of \mainfig{fig:ablation}.
The same scalar $b$ is added before the softmax to the logits of all sink keys, in all layers and heads, in the four denoising calls of every chunk after the window has rolled.
A stronger bias keeps raising the attention on the sink, but Total levels off below that of RePhase Forcing while DD falls.
At the default strength of RECAP-Forcing~\citep{xu2026recapforcing}, the sink receives about half of the attention, well above its share under RePhase Forcing, yet Total, Quality, and DD are all lower.

\begin{table}[!htb]
\centering
\caption{\textbf{Constant sink bias} ($S{=}10$, 32 prompts).
Sink: attention share of the sink along the rollout. $b=\ln 5$ is the default strength of RECAP-Forcing~\citep{xu2026recapforcing}.}
\label{tab:supp_bias}
\footnotesize
\setlength{\tabcolsep}{6pt}
\begin{tabular}{l cccc}
\toprule
 & Sink & Total$\uparrow$ & Quality$\uparrow$ & DD$\uparrow$ \\
\midrule
Deep Sink & 20.4\% & 79.02 & 83.29 & 58.8 \\
$b=0.3$ & 25.1\% & 79.27 & 83.06 & \textbf{60.4} \\
$b=0.6$ & 30.0\% & 79.45 & 83.27 & 58.9 \\
$b=1.0$ & 37.2\% & 79.95 & 83.64 & 59.8 \\
$b=1.5$ & 47.2\% & 80.40 & 83.97 & 54.7 \\
$b=\ln 5$ & 49.0\% & 80.44 & 84.02 & 54.3 \\
$b=2.0$ & 54.8\% & 80.46 & 83.85 & 49.6 \\
\midrule
\textbf{RePhase Forcing} & 33.8\% & \textbf{81.08} & \textbf{84.62} & 59.6 \\
\bottomrule
\end{tabular}
\end{table}

Rephasing raises the later sink frames more than the earlier ones, so we also bias only those frames (\cref{tab:supp_latebias}).
The late-half bias adds $b$ to the logits of sink frames $s=5$--$9$, and the ramped bias adds $0.7\cdot 2s/(S-1)$ to frame $s$, the shape of the position weights of the score.
Both move attention to the later frames as intended, but neither comes close to RePhase Forcing, and a stronger bias lowers DD.
A fixed preference for the later sink frames therefore does not reproduce the gain.

\begin{table}[!htb]
\centering
\caption{\textbf{Bias on the later sink frames} ($S{=}10$, 16 prompts). Late: sink frames 5--9 only. Ramp: $0.7\cdot 2s/(S-1)$ on frame $s$.}
\label{tab:supp_latebias}
\footnotesize
\setlength{\tabcolsep}{6pt}
\begin{tabular}{l ccc}
\toprule
 & Sink & Total$\uparrow$ & DD$\uparrow$ \\
\midrule
Deep Sink & 18.8\% & 78.55 & 71.9 \\
Late, $b=0.35$ & 20.8\% & 79.04 & 70.5 \\
Late, $b=0.7$ & 22.7\% & 78.47 & 65.4 \\
Late, $b=1.4$ & 29.9\% & 78.24 & 55.5 \\
Ramp, $0.7$ & 29.5\% & 78.73 & 61.1 \\
\midrule
\textbf{RePhase Forcing} & 32.4\% & \textbf{80.87} & \textbf{73.2} \\
\bottomrule
\end{tabular}
\end{table}

\begin{figure}[!htb]
    \centering
    \includegraphics[width=\linewidth]{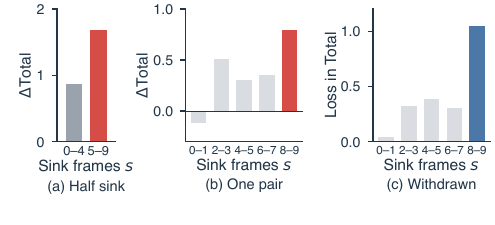}
    \caption{\textbf{Which sink frames matter} ($S=10$, $\mathcal{J}=\{3,4\}$, 16 prompts).
    (a)~Gain in Total over Deep Sink when only the five earliest or the five latest sink frames are rephased.
    (b)~Gain in Total when only the given pair of sink frames is rephased.
    (c)~Loss in Total when rephasing is withdrawn from the given pair only.}
    \label{fig:frame_windows}
\end{figure}

\smallskip
\noindent\textbf{Sink frames.}
With $S=10$ and $\mathcal{J}=\{3,4\}$, we rephase only part of the sink and keep the rest at its Deep Sink phase (\cref{fig:frame_windows}).
Rephasing the five latest sink frames gains $1.68$ Total over Deep Sink, against $0.87$ for the five earliest.
Among single pairs of adjacent frames, the last pair gains the most, and withdrawing rephasing from the last pair costs the most.
The latest sink frames contribute most, in agreement with Observation~2 of the main paper.
To separate how much the sink is read from which sink frames are read, a further control gives the sink the total attention share that rephasing produces but assigns the per-frame shares in reversed order.
It loses $2.04$ Total at $S=10$, $1.10$ at $S=5$, and $0.93$ at $S=3$.
The same amount of sink attention placed on the wrong frames is clearly worse, which supports a score that looks at the frame-wise response and not only at its sum.

\smallskip
\noindent\textbf{Band sets.}
\Cref{tab:supp_scan_sets} compares other band sets with the selected one on the same prompts.
At $S=10$, adding bands to $\{3,4\}$ changes Total by at most $0.04$, and replacing the pair with faster or slower bands lowers it.
At $S=3$, band~4 alone, the pair carried over from $S=10$, and the other tested pairs are all worse than the selected $\{2,4\}$ in both Total and DD.
On 64 further prompts at $S=3$, the selected $\{2,4\}$ again exceeds the carried-over $\{3,4\}$, by $0.86$ Total and $6.7$ DD.
Rephasing the whole probed range $\{0,\dots,4\}$ instead of the selected pair loses $1.00$ Total.
Rephasing all 22 bands is also worse than the selected set, by $0.62$ Quality and $0.42$ Total at $S=10$ and by $0.75$ Total at $S=3$, and the two selected bands alone exceed the other twenty bands rephased together by $0.69$ Total.
Among single bands at $S=10$, band~4 gives the largest gain in Total and band~3 the largest gain in DD.
Rephasing only in the first of the four denoising calls of a chunk already reaches the Total of rephasing in all four, so most of the effect arises in the first call.

\begin{table}[!htb]
\centering
\caption{\textbf{Band sets and denoising calls} (16 prompts). Each condition minus the selected configuration on the same prompts.}
\label{tab:supp_scan_sets}
\footnotesize
\setlength{\tabcolsep}{6pt}
\begin{tabular}{l l cc}
\toprule
Condition & Reference & $\Delta$Total & $\Delta$DD \\
\midrule
\multicolumn{4}{l}{\emph{(a) $S=10$}} \\
$\{3,4,5\}$ & $\{3,4\}$ & $+0.04$ & $-2.0$ \\
$\{1,3,4,5\}$ & $\{3,4\}$ & $+0.00$ & $-1.0$ \\
$\{1,2\}$ & $\{3,4\}$ & $-1.43$ & $-4.9$ \\
$\{5,6\}$ & $\{3,4\}$ & $-0.82$ & $+0.2$ \\
\midrule
\multicolumn{4}{l}{\emph{(b) $S=3$}} \\
$\{4\}$ & $\{2,4\}$ & $-1.07$ & $-15.8$ \\
$\{3,4\}$ (from $S=10$) & $\{2,4\}$ & $-0.77$ & $-11.5$ \\
$\{3,5\}$ & $\{2,4\}$ & $-2.33$ & $-16.4$ \\
$\{0,1\}$ & $\{2,4\}$ & $-2.79$ & $-16.2$ \\
\midrule
\multicolumn{4}{l}{\emph{(c) Denoising calls with rephasing, $S=10$, $\mathcal{J}=\{3,4\}$}} \\
Call 0 & Calls 0--3 & $-0.08$ & $-4.5$ \\
Calls 0--1 & Calls 0--3 & $+0.01$ & $-0.6$ \\
\bottomrule
\end{tabular}
\end{table}

\begin{figure}[!htb]
    \centering
    \includegraphics[width=0.62\linewidth]{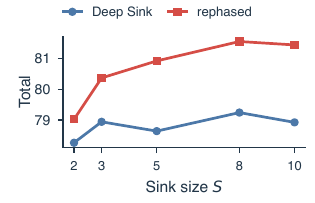}
    \caption{\textbf{Sinks of different sizes} (32 prompts).
    Total of Deep Sink and of rephasing with bands $\{3,4\}$ at every sink size $S$.}
    \label{fig:sink_sizes}
\end{figure}

\smallskip
\noindent\textbf{Sink size.}
\Cref{fig:sink_sizes} applies rephasing with the two bands of the main layout to sinks of 2, 3, 5, 8, and 10 frames.
Total increases over Deep Sink at every sink size, by $0.76$, $1.43$, $2.29$, $2.32$, and $2.52$.
Selecting the set for the layout improves on this fixed set for small sinks (main paper).

\begin{figure*}[!tp]
    \centering
    \includegraphics[width=0.69\textwidth]{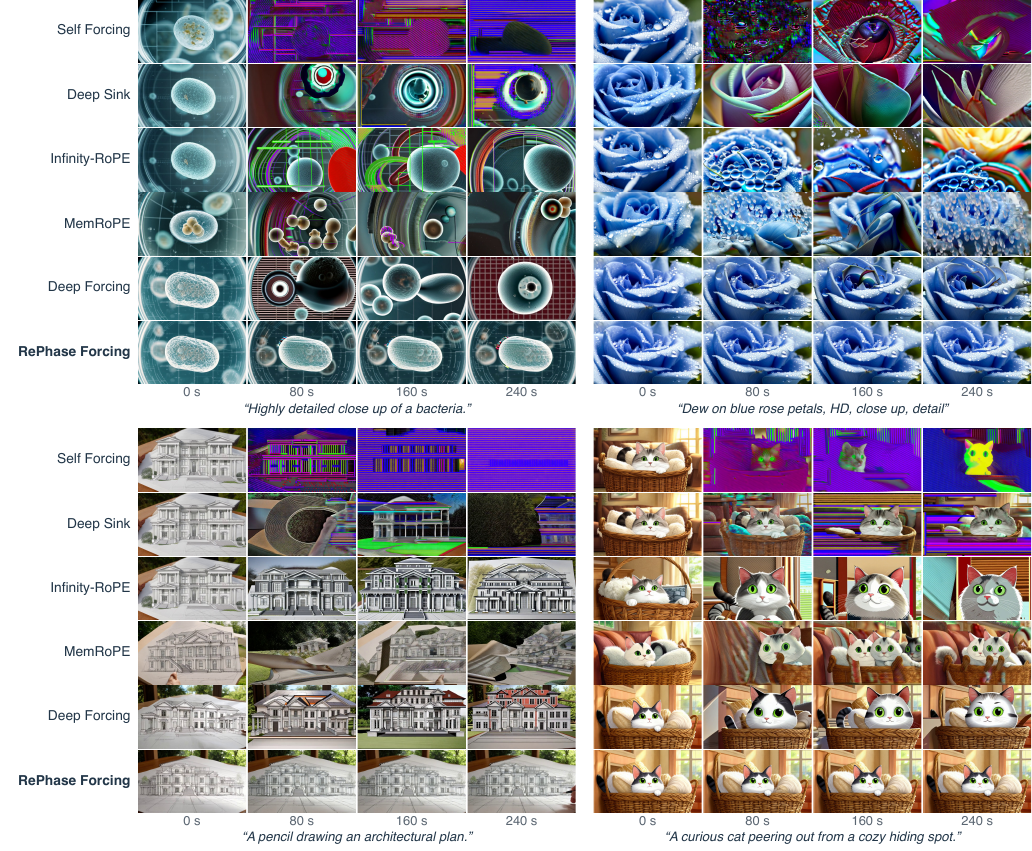}
    \caption{\textbf{Change over long rollouts} (Self Forcing, frames at 0, 80, 160, and 240\,s of the videos in \maintab{tab:main}).
    Top: prompts that describe a still scene. Bottom: prompts that fix the content of the scene.
    The change seen in the baselines replaces the subject, the style, or the scene of the prompt.}
    \label{fig:case}
\end{figure*}

\section{Inference cost}
\label{sec:supp_cost}

RePhase Forcing rotates the cached sink keys of the selected bands when they are read and adds no parameters and no cache entries.
For a 60\,s video on one RTX 4090, it adds about $3\%$ to the denoising time of Deep Sink at the same peak memory (\cref{tab:supp_cost}).
The band selection runs once for a cache layout and is not part of inference.

\begin{center}
\captionsetup{hypcap=false}
\captionof{table}{\textbf{Inference cost} (Self Forcing, 60\,s, one RTX 4090).}
\label{tab:supp_cost}
\footnotesize
\setlength{\tabcolsep}{6pt}
\begin{tabular}{l cc}
\toprule
 & Denoising time (s) & Peak memory (GiB) \\
\midrule
Deep Sink & 163.0 & 12.6 \\
\textbf{RePhase Forcing} & 168.4 & 12.6 \\
\bottomrule
\end{tabular}
\end{center}

\section{Change over long rollouts}
\label{sec:supp_change}

\begin{figure*}[!p]
    \centering
    \includegraphics[width=\linewidth]{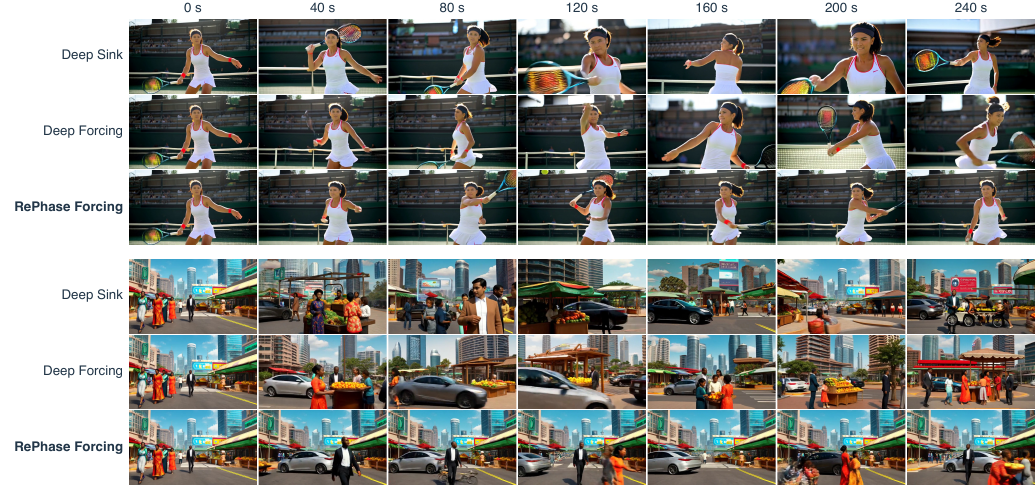}
    \caption{\textbf{Same start, 240\,s} (Self Forcing).
    Top: a tennis player, the prompt of \mainfig{fig:qualitative}. Bottom: a street scene in Lagos.
    The three methods start from the same initial noise. Columns are 0, 40, \dots, 240\,s.}
    \label{fig:qualitative_supp}
\end{figure*}

\begin{figure*}[!p]
    \centering
    \includegraphics[width=\textwidth]{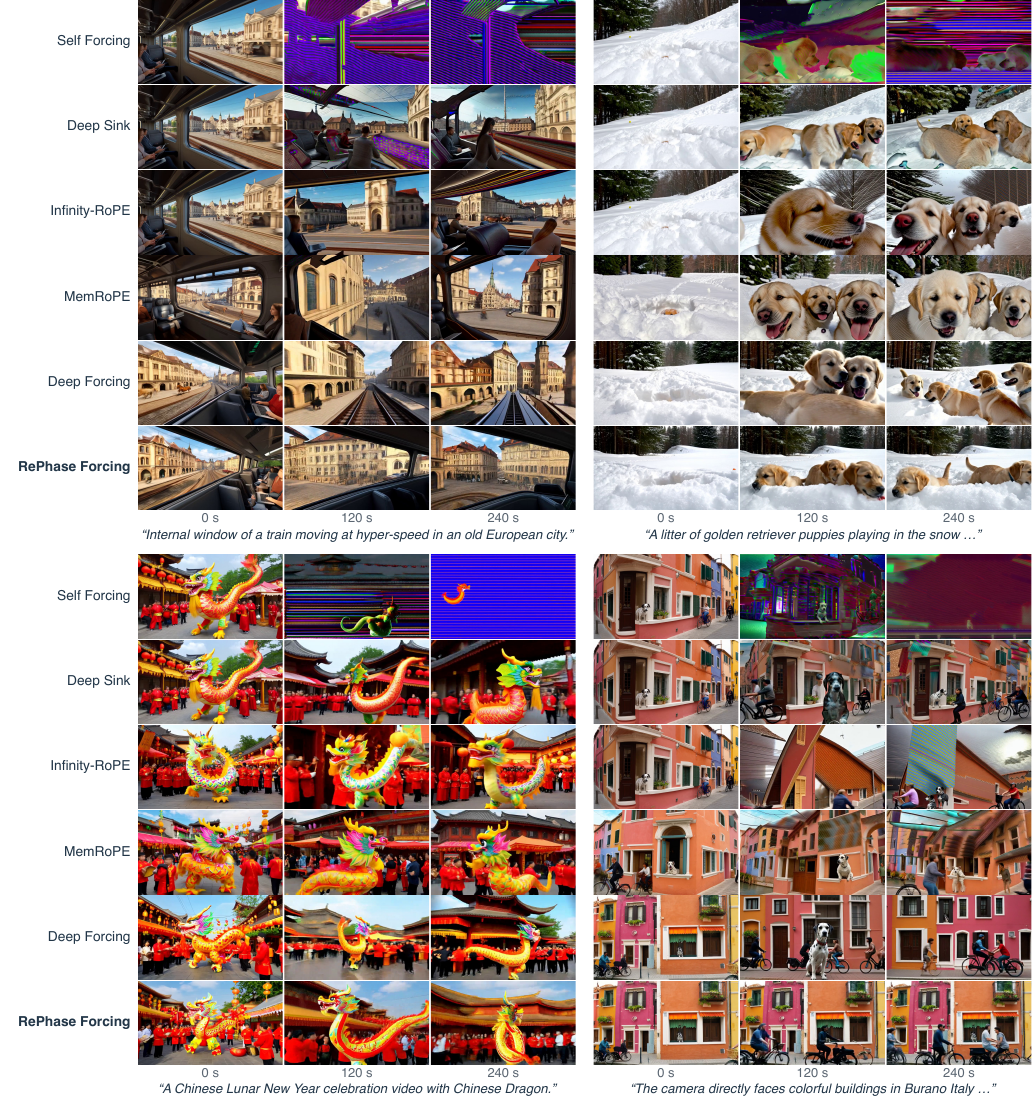}
    \caption{\textbf{Qualitative comparison of all methods at 240\,s} (Self Forcing, frames at 0, 120, and 240\,s of the videos in \maintab{tab:main}). Native Self Forcing breaks down, and the other baselines drift to other framings, scenes, or lighting. RePhase Forcing keeps the opening scene while the subject or camera continues to move.}
    \label{fig:qualitative_big}
\end{figure*}

\Cref{fig:case} shows four prompts whose scene should stay the same over the video.
The first two describe a still scene, a close-up of a bacterium and of a rose with dew.
For them a faithful video keeps the scene, and the change that the baselines show over 240\,s departs from the prompt: the bacterium is replaced by other shapes under every baseline, and the rose changes color or dissolves into texture under Deep Sink, Infinity-RoPE, and MemRoPE.
The other two fix the content of the scene.
Under Deep Forcing and Infinity-RoPE the pencil drawing turns into a rendered house, and the cat grows, changes its look, or is multiplied by MemRoPE.
RePhase Forcing keeps the bacterium, the rose, the drawing, and the cat in its basket over the whole video.
Native Self Forcing breaks down on all four prompts within the first minute, so the backbone alone does not hold these scenes either.
Prompts that ask for motion of the subject or the camera are shown in \cref{fig:qualitative_supp,fig:qualitative_big,fig:qualitative_more}.

\section{Additional qualitative results}
\label{sec:supp_qualitative}

\begin{figure*}[!p]
    \centering
    \includegraphics[width=\textwidth]{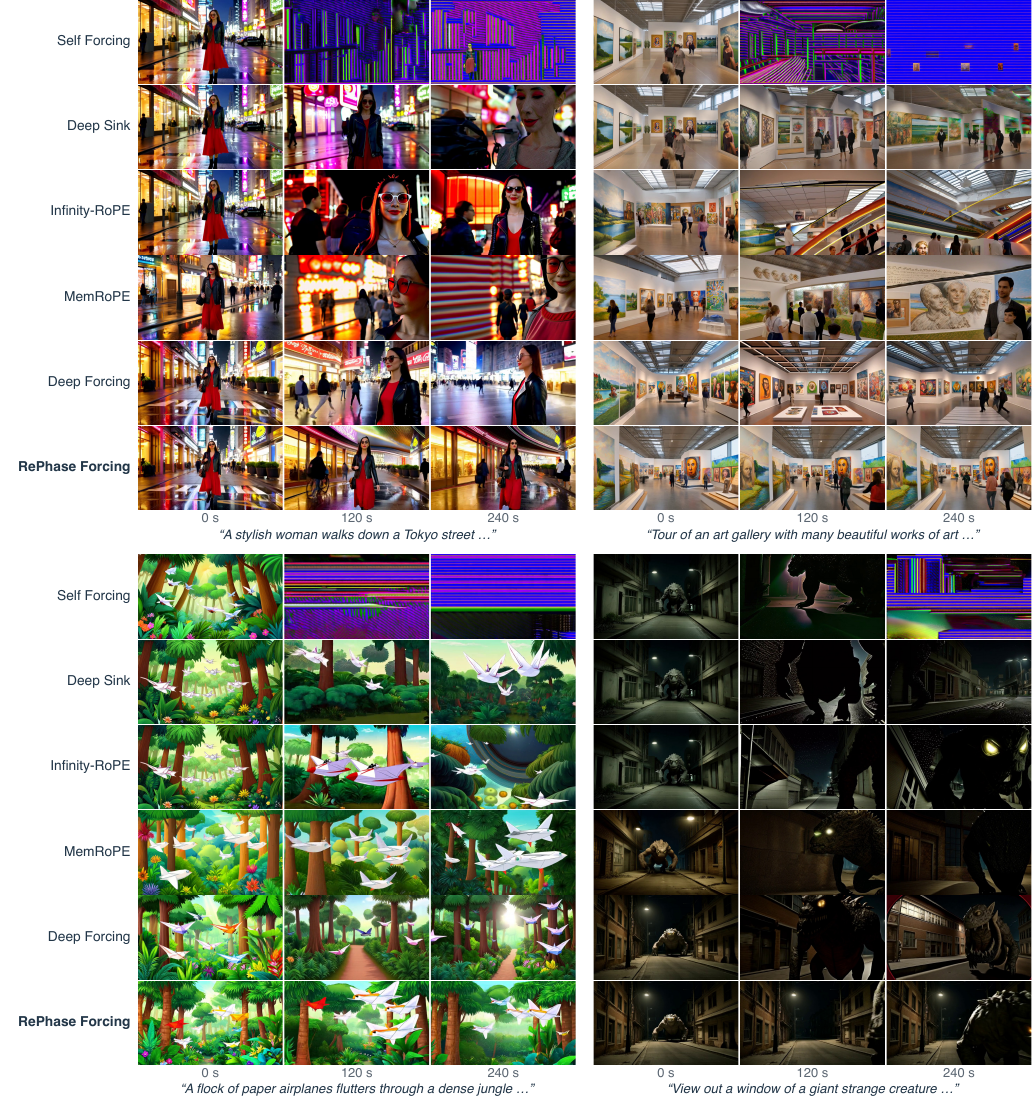}
    \caption{\textbf{Qualitative comparison of all methods at 240\,s, four more prompts} (Self Forcing, frames at 0, 120, and 240\,s of the videos in \maintab{tab:main}).
    The woman keeps walking, the visitors move through the gallery, the paper airplanes weave through the jungle, and the creature moves through the street, while RePhase Forcing keeps each subject and scene.}
    \label{fig:qualitative_more}
\end{figure*}

\Cref{fig:qualitative_supp} follows two prompts on Self Forcing over 240\,s, at seven times from 0 to 240\,s.
The three methods are generated from the same initial noise, so they share the opening frames and differ only in how the cache is kept and read.
\Cref{fig:qualitative_big,fig:qualitative_more} compare all six methods of the main comparison on eight further prompts.
The frames are taken from the generated videos without retouching.

\section{Limitations}
\label{sec:supp_limitations}

\noindent\textbf{Inherited backbone capacity.}
Read-time rephasing is training-free and introduces no new generative parameters, so it inherits the synthesis limits and biases of the underlying 1.3B pretrained backbone.
Fine-grained anatomy (such as articulated hands), small rendered text, complex physical interactions, and prompt-following errors already present in short clips remain bounded by the base generator.

\smallskip
\noindent\textbf{Shared band set across layers and heads.}
As noted in the main paper, RePhase Forcing applies a single layout-selected band set $\mathcal{J}$ uniformly across all transformer layers and attention heads.
Our layer-and-head analysis (\cref{sec:supp_quant}, \cref{fig:e3_layer_head}) confirms that positive band responses are broadly shared across heads rather than driven by a few outliers, which explains why a shared set works well in practice.
Selecting or weighting bands per layer or per head is a natural direction for future work.

\end{document}